\documentclass[10pt,twocolumn,letterpaper]{article}

\usepackage{arxiv}
\usepackage[T1]{fontenc}
\usepackage{multirow}
\usepackage{makecell}
\usepackage{colortbl}
\usepackage{bm}
\usepackage{tabularx}
\usepackage{fontawesome5}
\usepackage{pifont}

\newcommand{\ours}{\texorpdfstring{\raisebox{-0.009em}{\includegraphics[height=0.671em]{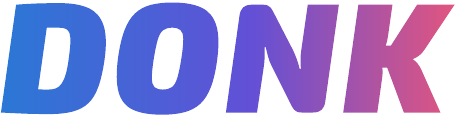}}}{DONK}\xspace}

\definecolor{tablehead}{HTML}{E9F0FA}
\definecolor{tablestripe}{HTML}{F5F8FD}
\definecolor{oursrow}{HTML}{DCE8F7}
\newcommand{\best}[1]{\textbf{#1}}
\newcommand{\second}[1]{\underline{\textit{#1}}}
\newcommand{\oursrow}{\rowcolor{oursrow}}
\newcommand{\stripe}{\rowcolor{tablestripe}}
\newcolumntype{Y}{>{\centering\arraybackslash}X}
\newcommand{\blockrow}[2]{\rowcolor{tablehead}\multicolumn{#1}{l}{\textbf{#2}}}
\newcommand{\resulthead}[1]{{\fontsize{7.5}{9}\selectfont\sffamily\bfseries\shortstack{#1}}}
\newcommand{\tablefont}{\fontsize{7.5}{9}\selectfont}

\newcommand{\cmark}{\ding{51}}
\newcommand{\xmark}{\ding{55}}
\definecolor{donkteal}{HTML}{178A9A}
\definecolor{tagNone}{HTML}{5D6275}
\definecolor{tagImplicit}{HTML}{AD620A}
\definecolor{tagExplicit}{HTML}{1B7558}
\newcommand{\byes}{\textcolor{donkteal}{\cmark}}
\newcommand{\bno}{\textcolor{black!28}{\xmark}}
\newcommand{\btag}[2]{{\setlength{\fboxsep}{1.2pt}\colorbox{#1!13}{\textcolor{#1}{\scriptsize\sffamily\bfseries\strut #2}}}}
\newcommand{\tNone}{\btag{tagNone}{None}}
\newcommand{\tImplicit}{\btag{tagImplicit}{Implicit}}
\newcommand{\tExplicit}{\btag{tagExplicit}{Explicit}}

\newcommand{\st}{\mathbf{s}}
\newcommand{\xt}{\mathbf{x}}
\newcommand{\act}{\mathbf{a}}

\definecolor{linkblue}{rgb}{0.21,0.49,0.74}
\usepackage[breaklinks,colorlinks,allcolors=linkblue]{hyperref}

\makeatletter
\patchcmd{\l@section}{\setlength\@tempdima{1.5em}}{\setlength\@tempdima{1.75em}}{}{\typeout{l@section patch failed}}
\patchcmd{\l@subsection}{{2.3em}}{{2.45em}}{}{\typeout{l@subsection patch failed}}
\makeatother

\title{\texorpdfstring{\raisebox{-0.3em}{\includegraphics[height=1.3em]{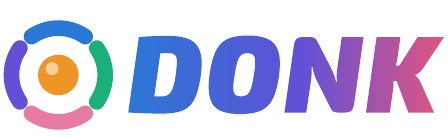}}}{DONK}: Multiplayer World Models with Generative World State}

\author{%
Guian Fang$^{1*}$ \quad
Dongyue Lu$^{1*}$ \quad
Shengju Qian$^{2}$ \quad
Xin Wang \quad
Mike Zheng Shou$^{1}$ \\[6pt]
\normalsize $^{1}$National University of Singapore \quad $^{2}$The Chinese University of Hong Kong \\[6pt]
\normalsize \faGlobe~\href{https://enderfga.cn/DONK}{Project Page} \quad
\faGithub~\href{https://github.com/Enderfga/DONK}{Code} \quad
\faCube~\href{https://huggingface.co/Enderfga/DONK}{Weights}
}

\begin{document}
\addtocontents{toc}{\protect\setcounter{tocdepth}{-1}}
\twocolumn[{%
\renewcommand\twocolumn[1][]{#1}%
\maketitle
\begin{center}
\captionsetup{type=figure}
\includegraphics[width=\linewidth]{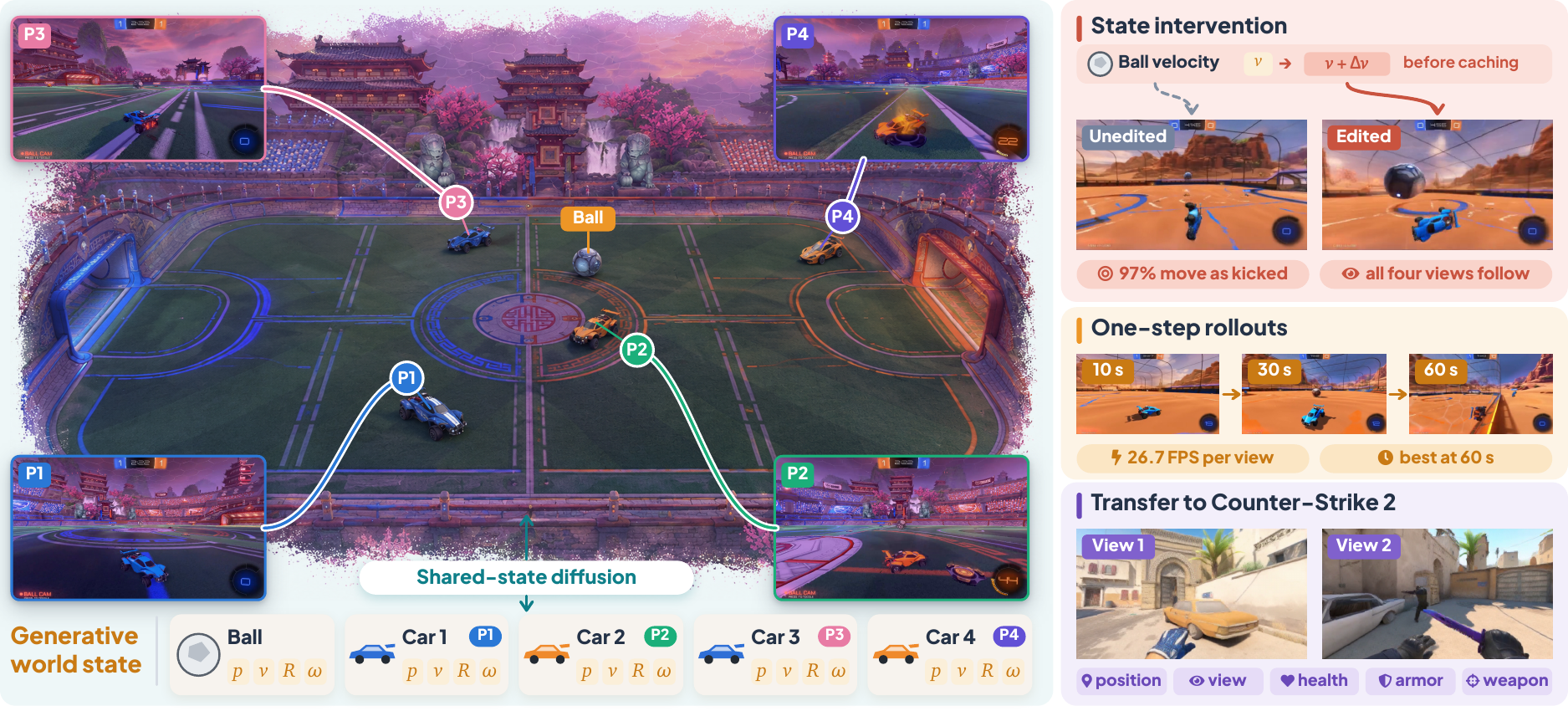}
\captionof{figure}{\textbf{Multiplayer world simulation with a generative world state.} Unlike multiplayer world models that exchange implicit features between views or render them from a separately simulated state, \ours generates all player views together with one shared row of entity tokens, each holding position $p$, velocity $v$, rotation $R$, and angular velocity $\omega$. \textit{Left:} four player views linked to their cars in an illustrated arena. \textit{Right:} a kick written into the ball state reaches all four views, the one-step model runs at 26.7\,FPS per view and gives the best one-minute rollouts, and the formulation transfers to Counter-Strike~2.}
\label{fig:teaser}
\end{center}
}]

\begingroup\renewcommand\thefootnote{$*$}\NoHyper\footnotetext{Equal contribution.}\endNoHyper\endgroup

\begin{abstract}
Multiplayer world models must synthesize consistent views of a shared environment while preserving the consequences of each player's actions. Existing approaches either leave physical state implicit in visual features or separate its evolution from video generation through an external state model. We present \ours, a multiplayer world model that jointly generates multi-view video and explicit entity states. \textbf{Shared-state diffusion} represents each entity as a token in a shared state row and denoises these tokens together with the video in one network. This formulation couples physical dynamics with visual synthesis, grounds all views in a common world state, and enables state readout and editing throughout a rollout. \textbf{Shared-state distillation} combines flow-map learning with on-policy distribution matching to produce video and state in a single step, and aligns every view with the generated state. On four-player Rocket League, our method achieves state-of-the-art performance, and its one-step model runs in \textbf{real time} while surpassing every compared method in visual quality, control, and cross-view consistency and giving the best one-minute rollouts. Edits of the generated state carry over to all four views, and experiments on Counter-Strike~2 show that the same design transfers to a second multiplayer game.
\end{abstract}

\section{Introduction}
\label{sec:intro}

Multiplayer world models aim to simulate interactive environments in which several players act simultaneously and observe the consequences from different viewpoints. They underpin applications in multiplayer games, interactive simulation, and embodied AI~\cite{liu2026gamma,huang2026multics,zhao2026khora}. Beyond plausible video, each view must depict the same evolving world, and each player's input must move the correct entity. When a car hits the ball in Rocket League, all four views must show the same collision, although the ball appears at a different scale, position, or not at all in each of them, and the hit must come from the car of the player who acted. Game engines meet these requirements with one shared physical state updated at every tick, and a multiplayer world model needs an equivalent of this state.

Existing approaches differ primarily in how they represent and update this state. Most multiplayer world models maintain it implicitly in video latents or shared tokens~\cite{hu2026mira,savva2026solaris,huang2026multics}, requiring the generator to infer entity dynamics from visual observations without an explicit state that can be inspected or edited~\cite{lu2026wrbench}. Other systems maintain explicit states through programs~\cite{huang2026pwm}, learned transition models~\cite{cai2026mass}, external memories~\cite{po2026multigen}, or estimators applied to generated video~\cite{ye2026worldcast}. These designs expose the world state but separate its evolution from video synthesis, making visual consistency depend on the coordination of distinct models. This motivates a unified formulation in which physical dynamics and visual synthesis are learned jointly, with an explicit state that both describes the generated world and governs its subsequent evolution. Real-time interaction further requires few-step generation~\cite{valevski2025gamengen,hu2026mira}. A few-step student trained on ground-truth histories, however, conditions on its own errors at inference~\cite{huang2025selfforcing}, and in a multiplayer model these errors pull the views apart on the same entities.

We address these challenges with \ours, which treats the physical state as a generative modality alongside video, as shown in \cref{fig:teaser}. \textbf{Shared-state diffusion} appends one row of entity tokens to the multi-view video grid and denoises both modalities at the same noise level. Predicting the state directly supervises entity dynamics within the video generator, while a single shared row in world coordinates connects all views to the same entities. The generated state supports physical readout and direct editing at every autoregressive step. For example, changing the generated ball velocity alters the shared history used by every camera, so that a single physical intervention consistently conditions subsequent generation across all player views. To enable real-time simulation, \textbf{shared-state distillation} carries the state through every stage of acceleration. A flow map~\cite{gu2026anyflow} moves the state row along the same jumps as the video, and distribution matching~\cite{yin2024dmd} on the student's own rollouts aligns the student state with the teacher. Because the state is explicit, distillation can further require every view to show the generated state, a target that models without state lack, so the one-step views agree on every entity.

We evaluate our method on Rocket League~\cite{hu2026mira} and Counter-Strike~2 against state-of-the-art multiplayer world models. On Rocket League, \ours surpasses all compared methods in visual quality, cross-view consistency, and contact accuracy under matched budgets, showing that a generated state keeps all views on one world. Its one-step model runs in \textbf{real time} at 26.7 frames per second per view and surpasses every compared method, including 10-step MIRA, in visual quality, control, cross-view consistency, and one-minute rollouts, so the coherence of the state survives acceleration. Edits of the generated state propagate to all four views, and the formulation transfers to Counter-Strike~2, where four steps reach the lowest gFID.

Our contributions are threefold:
\begin{itemize}[leftmargin=*,itemsep=1pt,topsep=2pt]
\item \textbf{Shared-state diffusion} couples explicit entity dynamics with multi-view video synthesis in one network, yielding a shared world state that supports readout and editing throughout a rollout.
\item \textbf{Shared-state distillation} combines flow-map learning and on-policy distribution matching over video and state and aligns every view with the generated state, bringing the joint model to real time.
\item \textbf{State-of-the-art multiplayer simulation} on Rocket League, where our real-time one-step model surpasses every compared method, with transfer to Counter-Strike~2, shows the effectiveness of generating state and video jointly for controllable, editable world modeling.
\end{itemize}

\section{Related Work}
\label{sec:related}

\noindent\textbf{Multiplayer World Models.}
World models simulate future observations with learned dynamics~\cite{ha2018world,hafner2023dreamerv3,yang2024unisim,bar2025nwm,agarwal2025cosmos,kong2025survey,huang2026solarwm,fan2026agentharness,lu2026orbia,lu2026see4d,liang2026worldlens}, and action-conditioned video generation learns playable simulators from recorded gameplay~\cite{kim2020gamegan,menapace2021playable,valevski2025gamengen,alonso2024diamond,bruce2024genie,yu2025gamefactory,huang2025vid2world,he2025matrixgame2,sun2025worldplay}. Multiplayer models extend this formulation to several players~\cite{zhu2026shareverse,hu2026metaworld,hu2026wantofight}, mostly by communicating across views. MIRA stacks four Rocket League views in a representation-autoencoder latent~\cite{zheng2025rae}, while Solaris concatenates two players' tokens for shared attention. $\gamma$-World, MultiWorld, and Multics organize this communication with shared hub tokens, a global state encoder, and group and global tokens. Prisma-World~\cite{sun2026prisma} jointly denoises camera-controlled agents, and WorldWeaver supervises register tokens with auxiliary heads. These methods coordinate views implicitly, whereas \ours, building on MIRA, generates an explicit state shared by all players.

\begin{table}[t]
\centering
\caption{\textbf{Comparison with multiplayer world models.} Where the world state lives and whether it can be read, edited, and generated in real time (RT).}
\label{tab:related_main}
\setlength{\tabcolsep}{3.5pt}
\renewcommand{\arraystretch}{1.1}
\footnotesize
\begin{tabularx}{\linewidth}{l c l *{3}{>{\centering\arraybackslash}X}}
\toprule
\rowcolor{tablehead}
\textbf{Method} & \textbf{State} & \textbf{State from} & \textbf{Read} & \textbf{Edit} & \textbf{RT} \\
\midrule
MIRA~\cite{hu2026mira} & \tNone & -- & \bno & \bno & \byes \\
\rowcolor{tablestripe}
Solaris~\cite{savva2026solaris} & \tNone & -- & \bno & \bno & \bno \\
WorldWeaver~\cite{mo2026worldweaver} & \tImplicit & Registers & \byes & \bno & \bno \\
\rowcolor{tablestripe}
$\gamma$-World~\cite{liu2026gamma} & \tImplicit & Hub tokens & \bno & \bno & \byes \\
MultiWorld~\cite{wu2026multiworld} & \tImplicit & Global encoder & \bno & \bno & \bno \\
\rowcolor{tablestripe}
Multics~\cite{huang2026multics} & \tImplicit & Group tokens & \bno & \bno & \bno \\
Khora~\cite{zhao2026khora} & \tExplicit & Separate model & \byes & \bno & \byes \\
\rowcolor{tablestripe}
WorldCast~\cite{ye2026worldcast} & \tExplicit & Estimator & \byes & \bno & \byes \\
MultiGen~\cite{po2026multigen} & \tExplicit & External memory & \byes & \byes & \byes \\
\midrule
\rowcolor{oursrow}
\textbf{Ours} & \tExplicit & \textbf{Joint generation} & \byes & \byes & \byes \\
\bottomrule
\end{tabularx}
\end{table}

\begin{figure*}[t]
  \centering
  \includegraphics[width=\linewidth]{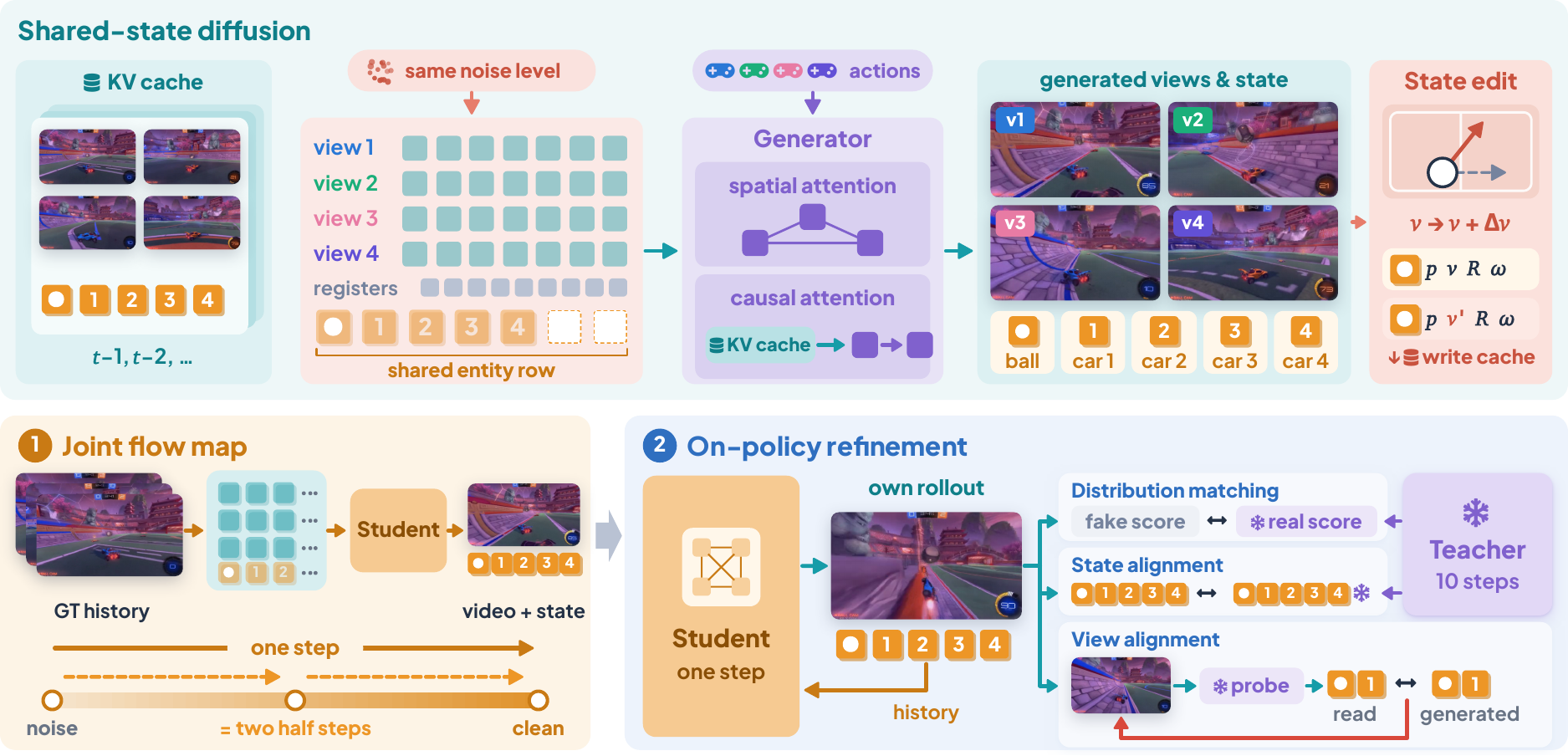}
  \caption{\textbf{Overview of \ours.} \textit{Top:} the generator denoises all player views and one shared row of entity tokens at the same noise level. Spatial attention couples the views with the state, causal attention reads the cache, and state edits are applied before each step is written back, as described in \cref{sec:local}. \textit{Bottom:} shared-state distillation, described in \cref{sec:distill}, reduces 10 steps to one. Stage~1 learns a joint flow map on ground-truth histories, and Stage~2 refines the student on its own rollouts by distribution matching and state alignment against the frozen teacher and by view alignment through a frozen probe.}
  \label{fig:overview}
\end{figure*}

\noindent\textbf{Explicit State in Multiplayer Models.}
Explicit-state systems coordinate views through a common world representation. Khora evolves a shared state board with a transition model over a static scene prior, MASS advances a typed state with a learned logic engine, and MultiGen~\cite{po2026multigen} keeps an editable minimap and agent states in an external memory updated by a dynamics module. WorldCast estimates player positions from generated video and injects them as camera-aligned fields. In these systems, state estimation or evolution is separate from view synthesis. ActionParty~\cite{pondaven2026actionparty} denoises subject tokens anchored at 2D image positions together with a single shared video, whereas \ours predicts the 3D physical state of every entity and all player views in one denoising network, coupling entity dynamics with the views they produce. \Cref{tab:related_main} summarizes these differences.

\noindent\textbf{State in Game World Models.}
Explicit state also supports structured dynamics and control in single-player world models~\cite{meng2026marionette}, complementing memories of past views~\cite{xiao2025worldmem,yu2025contextmemory,li2025vmem,hong2025relic,zhang2026solarwmmemory} and learned or post-trained physics~\cite{sanchez2020gns,li2025pisa}. Marionette renders predicted articulated 3D character states into control videos. Code and program world models execute rules that maintain the state for video generation~\cite{chen2026cwm,liao2026streamingcwm,chi2026agentgarten}, while generative renderers synthesize images from engine outputs~\cite{zhan2026magpie,alaya2026renderer,nvidia2026streamrender,fang2026solarrenderer}. GameWAM~\cite{guo2026gamewam} jointly generates video and keyboard--mouse actions, following World Action Models~\cite{ye2026dreamzero}. We instead condition on player actions and generate their physical and visual consequences together, extending explicit state to a shared, editable multiplayer world.

\section{Methodology}
\label{sec:method}

\ours generates the views of all players together with the physical state of the world they observe. We describe the multiplayer autoregressive video model we build on in \cref{sec:base}, add the state as a jointly generated modality in \cref{sec:local}, and distill the joint model into a one-step generator for real-time rollouts in \cref{sec:distill}, as illustrated in \cref{fig:overview}.

\subsection{Multiplayer Autoregressive Video Diffusion}
\label{sec:base}

\noindent\textbf{Problem Formulation.}
We aim to simulate a shared world observed by $P$ players and containing $E$ physical entities, such as the ball and cars in Rocket League. At latent step $t$, player $i$ provides action $\act_t^i$ and observes video represented by $\xt_t^i$. Entity $e$ has a state vector $\st_t^e$ describing its physical attributes, and $\st_t=\{\st_t^e\}_{e=1}^{E}$ collects the world state. Given past observations and current actions, the model predicts
\begin{equation}
\xt_t^{1:P},\, \st_t \sim p_\theta\big(\,\cdot \mid \xt_{<t}^{1:P}, \st_{<t}, \act_{\le t}^{1:P}\big).
\label{eq:task}
\end{equation}
We denote the combined player latents by $\xt_t$, the joint video--state output by $\mathbf{z}_t=(\xt_t,\st_t)$, and the history and actions by $h_t=(\xt_{<t},\st_{<t},\act_{\le t})$.

\noindent\textbf{Latent Space.}
To generate in a space that keeps semantic structure and is cheap to decode, we follow MIRA and encode frames with a representation autoencoder: frozen DINOv3~\cite{simeoni2025dinov3} features are compressed in space and time by a trainable layer, and a ViT decoder maps the latent back to pixels. Each latent step covers two consecutive frames. We keep the temporal factor at two because a stronger temporal compression merges more ball contacts into a single latent step, where the moment of impact can no longer be resolved, while the motion within a step stays small.

\noindent\textbf{Autoregressive Flow Matching.}
The generator predicts each latent step from the previous ones and from the players' actions. Following diffusion models and flow matching~\cite{ho2020ddpm,lipman2023flow,liu2023rectified}, we corrupt $\xt_t$ to $\xt_t^\tau=(1-\tau)\xt_t+\tau\bm{\epsilon}_x$ at noise level $\tau\in[0,1]$ with Gaussian noise $\bm{\epsilon}_x$ and train the video output $v_\theta^x$ to predict the velocity $\bm{\epsilon}_x-\xt_t$,
\begin{equation}
\mathcal{L}_x=\mathbb{E}_{t,\tau,\bm{\epsilon}_x}\big\|v_\theta^x(\xt_t^\tau,\tau\mid \xt_{<t},\act_{\le t})-(\bm{\epsilon}_x-\xt_t)\big\|^2,
\label{eq:fm}
\end{equation}
where the history $\xt_{<t}$ is clean. The transformer factorizes attention into spatial attention within each latent step and causal temporal attention at each token position, so that inference generates one step at a time from the cached keys and values of the past. Since training sees ground-truth history while inference conditions on its own outputs, we slightly re-noise the generated history before caching it, which makes the model tolerant to its own errors.

\noindent\textbf{Multiplayer Grid.}
To generate all views consistently in one network, we stack the token grids of the $P$ views along the height axis into one grid per latent step, followed by a row of learned register tokens. Spatial attention therefore spans all views, which lets the model keep them consistent within a step, while temporal attention follows each view through time. Player actions enter every block through adaptive layer normalization~\cite{peebles2023dit}. We concatenate them in player order into one vector on Rocket League, as in MIRA, since four players chase one ball, and condition each view only on its own player's action on Counter-Strike~2, where players rarely see each other. As in MIRA, the multiplayer model starts from a single-player model on the same data.

\subsection{Shared-State Diffusion}
\label{sec:local}

The video model above keeps the world implicit in its latents, so it must infer from pixels how entities move and interact, and its state can be neither read nor edited. Systems that keep an explicit state outside the generator expose it, but the generator then renders whatever state it receives and never learns how the world evolves. We therefore make the state an output of the same generator, so that predicting the next state supervises the dynamics behind the next frame, which we call \textbf{joint dynamics prediction}. Each entity has one state in world coordinates that every view attends to, a \textbf{shared world state}, so all cameras show the same entities.

\noindent\textbf{From Entities to State Vectors.}
To supervise motion explicitly, we represent each entity by its position, linear velocity, rotation, and angular velocity, giving 15 values per video frame. Rotation uses the first two columns of the rotation matrix~\cite{zhou2019rotation}, which, unlike quaternions, never flips sign between adjacent frames. In Rocket League, the entities are the ball and four cars. Since the video codec compresses two frames into each latent step, $\st_t^e\in\mathbb{R}^{d_s}$ concatenates both frames' state vectors, giving $d_s=30$. This preserves supervision at the original video frame rate. In physical units the state varies far less than the video latent, so the same noise would erase the state at much lower noise levels than the frames. We therefore normalize each attribute to unit variance, separately for balls and cars, which gives the state the signal level of the video latent and lets one noise schedule serve both modalities.

\noindent\textbf{From State Vectors to Entity Tokens.}
To expose individual entities to visual attention, we encode each normalized state vector as one token,
\begin{equation}
\mathbf{q}_t^e=\phi_s(\st_t^e)+\mathbf{b}_e\in\mathbb{R}^{d},
\label{eq:token}
\end{equation}
where $\phi_s$ is a learned encoder shared across entities, $\mathbf{b}_e$ is a learned entity identity embedding, and $d$ is the transformer width. The physical state dimension $d_s$ is thus distinct from the token embedding dimension $d$. Car tokens are ordered by player, so that car $i$ corresponds to view $i$ and to the action of player $i$, which binds each player's input to the correct car. The shared encoder embeds physical attributes in a common feature space, while identity embeddings retain entity correspondence across time.

\noindent\textbf{One Shared State Row.}
To couple all views to a common world state, we append one shared entity-token row below the register row of the multiplayer grid, with learned padding in unused columns. Within each latent step, spatial attention lets the video tokens of every view interact with the entity tokens, so that every view must agree with the same row. Across steps, causal temporal attention connects each entity's slot to the same slot in its history, preserving identity as the entity moves. Before the output head, the state row is separated, and a shared decoder maps each entity token to its state velocity. The state thus adds one token row and leaves the video pathway unchanged.

\noindent\textbf{Joint Denoising.}
If the current state were clean while its frame is noisy, the network could copy the motion from the state instead of predicting it, and would never learn how the world evolves. We therefore corrupt state and video at the same noise level, forming $\mathbf{z}_t^\tau=(1-\tau)\mathbf{z}_t+\tau\bm{\epsilon}$ with $\bm{\epsilon}=(\bm{\epsilon}_x,\bm{\epsilon}_s)$, so that the entity encoder takes the noisy state $\st_t^{e,\tau}$. The state output $v_\theta^s$ of the same network adds a term of the same form as \cref{eq:fm},
\begin{equation}
\mathcal{L}=\mathcal{L}_x+\lambda\,\mathbb{E}_{t,\tau,\bm{\epsilon}}\big\|v_\theta^s(\mathbf{z}_t^\tau,\tau\mid h_t)-(\bm{\epsilon}_s-\st_t)\big\|^2,
\label{eq:joint}
\end{equation}
where $\mathcal{L}_x$ now also conditions on $h_t$. The flow velocities describe transport along the denoising path, while physical position and velocity remain entries of the state vector. We average each loss over its elements, and since both terms start at the same magnitude after normalization, we set $\lambda=1$. Past states enter as clean context in the same way as past frames, and a learned start token precedes the first step.

\noindent\textbf{Autoregressive Readout and Editing.}
Because the state is generated, a rollout yields the frames of every player together with the trajectories of every entity. To edit the world, we modify selected attributes of the generated $\st_t$ before the step is written into the key--value cache, so that all later steps are generated from the edited state. Writing the edit after caching would leave the original state in the context of every later step, so this order determines whether the edit takes effect. A ball-velocity impulse thus modifies the common history of all cameras, providing unified physical control over subsequent video and state generation.

\noindent\textbf{Transfer to Counter-Strike 2.}
We apply the same shared-state diffusion framework to Counter-Strike~2 by adapting the entity attributes. Each player state contains position, velocity, view direction, health, armor, alive and airborne indicators, and weapon class. Slots are ordered relative to the rendered player: self, teammates, then opponents. To capture rapid camera motion, the codec preserves individual frames. Weapon identity also conditions the generator.

\subsection{Shared-State Distillation}
\label{sec:distill}

\begin{table*}[t]
\centering
\caption{\textbf{Comparison with state-of-the-art multiplayer world models on Rocket League.} $\dagger$ marks schemes reproduced on our backbone, and Edit marks whether the frames follow an edit of the generated state. Best in each block in bold, second underlined.}
\label{tab:main_comparison}
\tablefont
\setlength{\tabcolsep}{2.5pt}
\renewcommand{\arraystretch}{1.18}
\begin{tabularx}{\linewidth}{l*{11}{Y}}
\toprule
\rowcolor{tablehead}
& \multicolumn{4}{c}{{\itshape Quality and control}} & \multicolumn{2}{c}{{\itshape Multiplayer}} & \multicolumn{2}{c}{{\itshape Contact}} & \multicolumn{2}{c}{{\itshape 60 seconds}} & \\
\rowcolor{tablehead}
\resulthead{Method} & \resulthead{gFID$\downarrow$} & \resulthead{gFVD$\downarrow$} & \resulthead{gFDD$\downarrow$} & \resulthead{ARR$\uparrow$} & \resulthead{Attrib.$\uparrow$} & \resulthead{X-view$\downarrow$} & \resulthead{Car$\downarrow$} & \resulthead{Bounce$\downarrow$} & \resulthead{gFID$\downarrow$} & \resulthead{gFVD$\downarrow$} & \resulthead{Edit} \\
\midrule
\blockrow{12}{Rocket League, same budget} \\
MIRA~\cite{hu2026mira} & \second{12.87} & \second{144.0} & 0.646 & \best{0.937} & \second{0.854} & \second{1.312} & 1.535 & \second{0.889} & -- & -- & \bno \\
\stripe Solaris$^\dagger$~\cite{savva2026solaris} & 13.10 & 149.2 & 0.662 & 0.926 & 0.844 & 1.342 & \second{1.469} & 0.906 & -- & -- & \bno \\
$\gamma$-World$^\dagger$~\cite{liu2026gamma} & 13.35 & 153.1 & 0.707 & \second{0.931} & 0.849 & 1.542 & 1.601 & 0.914 & -- & -- & \bno \\
\stripe WorldCast$^\dagger$~\cite{ye2026worldcast} & 13.08 & 161.7 & \second{0.587} & 0.846 & 0.686 & 1.371 & 1.743 & 1.399 & -- & -- & \bno \\
\oursrow \textbf{Ours, 10 steps} & \best{11.81} & \best{131.6} & \best{0.509} & \best{0.937} & \best{0.861} & \best{1.118} & \best{1.448} & \best{0.800} & -- & -- & \byes \\
\midrule
\blockrow{12}{Rocket League, full schedule} \\
MultiWorld~\cite{wu2026multiworld} & 53.28 & 610.3 & 8.447 & 0.565 & 0.095 & 3.056 & 3.645 & 3.964 & -- & -- & \bno \\
\stripe Multics~\cite{huang2026multics} & 22.87 & 208.2 & 7.605 & 0.891 & 0.775 & 3.453 & 1.762 & 1.525 & -- & -- & \bno \\
MIRA & 12.48 & 131.1 & 0.568 & 0.942 & 0.873 & 1.035 & \best{1.380} & 0.841 & 17.70 & 226.9 & \bno \\
\stripe MIRA, 4 steps (PSD) & 12.79 & 137.4 & 0.640 & 0.932 & 0.854 & 1.063 & 1.487 & 0.888 & 17.49 & 215.6 & \bno \\
MIRA, 1 step (PSD) & 13.22 & 150.7 & 0.673 & 0.938 & 0.864 & 1.058 & 1.466 & 0.846 & 17.78 & 223.1 & \bno \\
\oursrow \textbf{Ours, 10 steps} & \second{12.28} & 130.0 & 0.571 & 0.942 & 0.879 & 1.033 & \second{1.403} & \best{0.744} & 17.97 & 226.4 & \byes \\
\oursrow \textbf{Ours, 4 steps} & 12.41 & \best{126.6} & \second{0.547} & \best{0.951} & \best{0.896} & \second{1.013} & 1.479 & \second{0.828} & \second{17.29} & \second{211.4} & \byes \\
\oursrow \textbf{Ours, 1 step} & \best{12.23} & \second{128.7} & \best{0.535} & \second{0.949} & \second{0.890} & \best{0.990} & 1.470 & 0.876 & \best{17.17} & \best{206.2} & \byes \\
\bottomrule
\end{tabularx}
\end{table*}

The joint model already generates causally, one latent step at a time, but each step takes 10 denoising steps, too slow for interactive play. Building on few-step generation~\cite{salimans2022progressive,song2023consistency,frans2025shortcut,geng2025meanflow} and autoregressive video diffusion~\cite{chen2024diffusionforcing,yin2025causvid}, in particular training on the model's own rollouts~\cite{huang2025selfforcing,zhao2026maskforcing}, we reduce this to a single denoising step in two stages. Stage~1 trains a student on ground-truth histories to jump from noise to the clean video and state in one step. Since the student conditions on its own outputs at inference, Stage~2 fine-tunes it on its own rollouts against the frozen teacher, improving cross-view agreement and contact dynamics.

\noindent\textbf{Stage 1: Joint Flow-Map Learning.}
To reduce denoising steps, we follow AnyFlow~\cite{gu2026anyflow} and train a student flow map $F_\theta$ with both a starting noise level $\tau$ and a target level $r$:
\begin{equation}
F_\theta(\mathbf{z}_t^\tau,\tau,r\mid h_t)\approx\mathbf{z}_t^r,
\label{eq:flowmap}
\end{equation}
where $0\leq r<\tau\leq1$. The map jointly advances all player views and entity states across noise levels. Setting $\tau=1$ and $r=0$ produces a complete sample in one step, and chaining jumps through intermediate levels gives four-step sampling from the same student without retraining.

Stage~1 trains video and state outputs on ground-truth histories with an objective $\mathcal{L}_{\mathrm{map}}$ that combines diffusion, consistency, and arbitrary-jump terms. The diffusion objective supervises local flow velocities. Consistency and arbitrary-jump terms train a jump from $\tau$ to $r$ to match two shorter jumps through their midpoint, so that accuracy learned on short jumps carries over to long ones.

\noindent\textbf{Stage 2: On-Policy Refinement.}
A one-step flow map trained on ground-truth histories keeps per-view quality but lets the views drift apart on the shared ball, and its errors enter the history of later steps. Stage~2 therefore lets the student generate long rollouts from its own outputs and uses the frozen teacher to supervise each new step, conditioned on the student's generated history and the actions. Gradients update only the step being generated, and the cached history is treated as a fixed condition.

\noindent\textbf{On-Policy Distribution Matching.}
To supervise each new step, we apply distribution matching distillation~\cite{yin2024dmd2} to the joint output. Let $\hat{\mathbf{z}}$ denote a student-generated joint step and $\hat{\mathbf{z}}^\tau$ its noised version. The frozen teacher estimates a score $f_{\mathrm{real}}$ for the target distribution, while an online model fitted to student outputs estimates the student-distribution score $f_{\mathrm{fake}}$. Each score estimates the gradient of log density with respect to the noisy joint sample. Both models condition on the same actions and generated history. We omit these arguments below and define $\Delta f_\tau=f_{\mathrm{fake}}(\hat{\mathbf{z}}^\tau,\tau)-f_{\mathrm{real}}(\hat{\mathbf{z}}^\tau,\tau)$. The student update takes the form
\begin{equation}
\nabla_\theta\mathcal{L}_{\mathrm{DMD}}=\mathbb{E}_{\tau,\bm{\epsilon}}\!\left[w(\tau)\,\Delta f_\tau\,\frac{\partial\hat{\mathbf{z}}}{\partial\theta}\right],
\label{eq:dmd}
\end{equation}
where $w(\tau)$ scales the gradient contribution at each noise level. The teacher remains fixed while the online score model tracks the evolving student distribution. The score difference jointly supervises visual and physical evolution.

\noindent\textbf{State and View Alignment.}
Distribution matching supervises the joint output only at the level of distributions. We complement it with two paired targets in the same objective, one for the state and one for the views. For the state, the teacher samples $\tilde{\st}_t$ from the same noise and history as the student, and the student state $\hat{\st}_t$ is aligned to it by $\mathcal{L}_{\mathrm{state}}=\|\hat{\st}_t-\operatorname{sg}(\tilde{\st}_t)\|^2$, where $\operatorname{sg}$ stops gradients. For the views, we require each generated view to show the state it is generated with. On Rocket League, a frozen state probe trained on ground-truth latents reads the ball and the ego car from the latents of view $i$, giving $\hat{\mathbf{r}}_t^i$, which we align with $\hat{\mathbf{y}}_t^i$, the entries of $\hat{\st}_t$ for the ball and car~$i$,
\begin{equation}
\mathcal{L}_{\mathrm{read}}=\mathbb{E}_{t,i}\,\operatorname{MSE}\!\left(\hat{\mathbf{r}}_t^i,\operatorname{sg}(\hat{\mathbf{y}}_t^i)\right),
\label{eq:readout}
\end{equation}
where both terms are normalized per entity type and $\operatorname{MSE}$ averages over their physical attributes. The stopped gradient restricts this term to the video. Stage~2 thus minimizes
\begin{equation}
\mathcal{L}_{\mathrm{S2}}=\mathcal{L}_{\mathrm{DMD}}+\lambda_{\mathrm{map}}\mathcal{L}_{\mathrm{map}}+\lambda_{\mathrm{state}}\mathcal{L}_{\mathrm{state}}+\lambda_{\mathrm{read}}\mathcal{L}_{\mathrm{read}},
\label{eq:stage2}
\end{equation}
where $\mathcal{L}_{\mathrm{map}}$ is kept from Stage~1 to preserve one-step quality and the $\lambda$ weight the terms.

\section{Experiments}
\label{sec:experiments}

We first compare with existing multiplayer world models in \cref{sec:exp_compare}, then identify in \cref{sec:exp_ablation} which state and distillation mechanisms produce the gains, and finally show in \cref{sec:exp_engine} that the accelerated model supports world editing, sustained rollouts, and real-time generation.

\subsection{Experimental Setup}
\label{sec:setup}

\noindent\textbf{Data and Protocol.}
We train on MIRA's public Rocket League data at 20\,FPS and on Counter-Strike~2 matches on Dust~II at 30\,FPS with player states, and test on 256 4-second clips per game and 64 one-minute Rocket League clips, all from matches disjoint from training.

\begin{table}[t]
\centering
\caption{\textbf{Comparison on Counter-Strike~2.} $\dagger$ marks reproduced communication schemes.}
\label{tab:cs2_comparison}
\tablefont
\setlength{\tabcolsep}{2.3pt}
\renewcommand{\arraystretch}{1.18}
\begin{tabularx}{\linewidth}{l*{6}{Y}}
\toprule
\rowcolor{tablehead}
\resulthead{Method} & \resulthead{gFID$\downarrow$} & \resulthead{gFVD$\downarrow$} & \resulthead{gFDD$\downarrow$} & \resulthead{ARR$\uparrow$} & \resulthead{Attrib.$\uparrow$} & \resulthead{Edit} \\
\midrule
\blockrow{7}{Counter-Strike 2, same budget} \\
MIRA~\cite{hu2026mira} & 43.39 & 672.3 & 2.205 & 0.685 & 0.400 & \bno \\
\stripe Solaris$^\dagger$~\cite{savva2026solaris} & 42.47 & 638.7 & \second{2.197} & \best{0.690} & 0.416 & \bno \\
$\gamma$-World$^\dagger$~\cite{liu2026gamma} & 43.09 & 673.6 & 2.206 & \second{0.688} & \second{0.419} & \bno \\
\stripe WorldCast$^\dagger$~\cite{ye2026worldcast} & \second{42.29} & \second{612.7} & 2.280 & 0.681 & \second{0.419} & \bno \\
\oursrow \textbf{Ours, 10 steps} & \best{42.23} & \best{601.4} & \best{2.180} & \second{0.688} & \best{0.420} & \byes \\
\midrule
\blockrow{7}{Counter-Strike 2, full schedule} \\
MultiWorld~\cite{wu2026multiworld} & 54.20 & 797.3 & 8.787 & 0.629 & 0.310 & \bno \\
\stripe Multics~\cite{huang2026multics} & \second{37.72} & \best{409.6} & 5.681 & 0.665 & 0.422 & \bno \\
MIRA & 41.48 & 588.2 & 2.301 & 0.693 & 0.425 & \bno \\
\oursrow \textbf{Ours, 10 steps} & 40.84 & 563.4 & 2.168 & \second{0.709} & 0.438 & \byes \\
\oursrow \textbf{Ours, 4 steps} & \best{36.04} & \second{429.1} & \best{1.810} & 0.695 & \second{0.442} & \byes \\
\oursrow \textbf{Ours, 1 step} & 41.34 & 586.8 & \second{1.852} & \best{0.755} & \best{0.490} & \byes \\
\bottomrule
\end{tabularx}
\end{table}

\begin{figure*}[t]
  \centering
  \includegraphics[width=\linewidth]{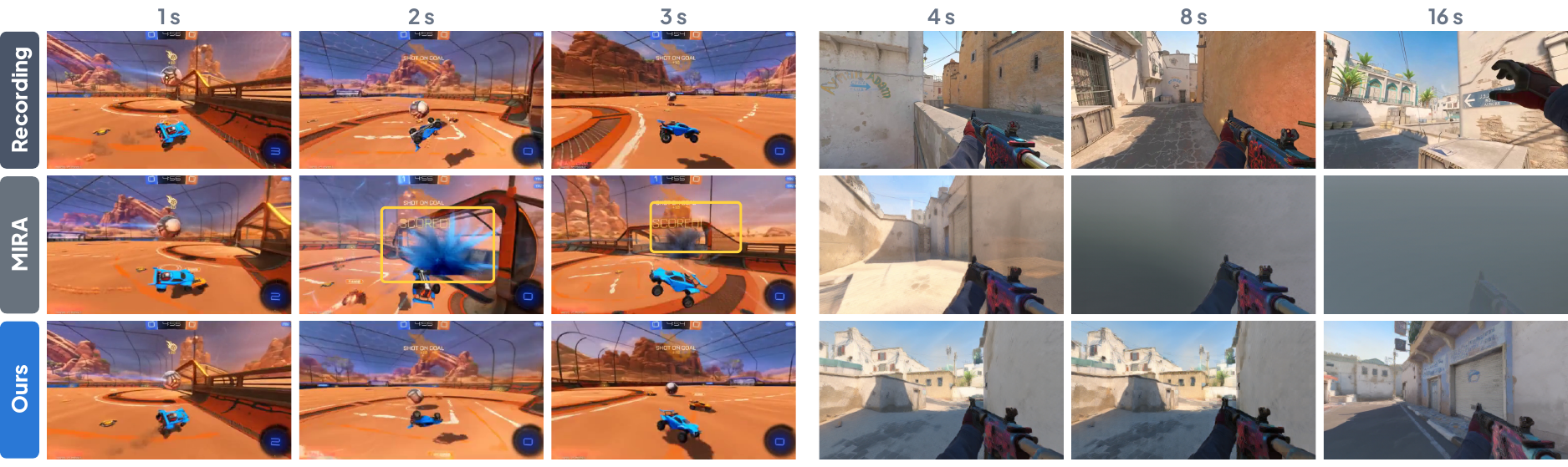}
  \caption{\textbf{Qualitative comparison.} Recording, 10-step MIRA, and our one-step model from the same context and actions. \textit{Left:} MIRA generates a goal absent from the recording (outlined). \textit{Right:} MIRA fades into a uniform fog.}
  \label{fig:qualitative}
\end{figure*}

\noindent\textbf{Baselines and Training.}
We retrain MIRA~\cite{hu2026mira}, MultiWorld~\cite{wu2026multiworld}, and Multics~\cite{huang2026multics} from their released code, the latter two with official recipes and Multics without camera input, so that every method receives the same inputs. Since the pipelines of Solaris~\cite{savva2026solaris}, $\gamma$-World~\cite{liu2026gamma}, and WorldCast~\cite{ye2026worldcast} exceed our training budget or depend on game-specific data, we reproduce their communication mechanisms on our backbone, a 4.7B-parameter model trained from scratch. All methods on this backbone share 30k single-player and 30k multiplayer steps on Rocket League or 10k on Counter-Strike~2. The full schedule extends MIRA and ours to 100k multiplayer steps on Rocket League and 20k on Counter-Strike~2, with MIRA's progressive self-distillation (PSD) for one and four steps.

\noindent\textbf{Evaluation Metrics.}
\textit{Quality and control} use gFID~\cite{heusel2017fid}, gFVD~\cite{unterthiner2018fvd}, gFDD~\cite{stein2023exposing,simeoni2025dinov3}, and MIRA's action recoverability ratio (ARR), the accuracy of a frozen probe at recovering the pressed keys. For \textit{multiplayer coherence}, we introduce attribution, how much more each player's actions show in their own view than in the others, and cross-view error (X-view), the disagreement of the ball positions that a frozen state probe reads from the four views. \textit{Contact errors} score the ball this probe reads after car contacts and bounces against straight-line extrapolation, and \textit{long-rollout} scores give gFID and gFVD in the last 10 seconds of one-minute rollouts. View alignment in Stage~2 uses the same probe, yet our 10-step teacher, trained without it, already leads in cross-view and contact errors under matched budgets. The appendix details all metrics and schedules.

\subsection{Comparison with Existing Methods}
\label{sec:exp_compare}

\begin{table}[t]
\centering
\caption{\textbf{Ablation on how the state enters the model.} Four-player Rocket League, 10k multiplayer steps from each variant's single-player model. The gray oracle row uses the recorded state.}
\label{tab:ablation_state}
\tablefont
\setlength{\tabcolsep}{1.08pt}
\renewcommand{\arraystretch}{1.18}
\begin{tabular}{l*{8}{c}}
\toprule
\rowcolor{tablehead}
& \multicolumn{4}{c}{{\itshape Quality and control}} & \multicolumn{2}{c}{{\itshape Multiplayer}} & \multicolumn{2}{c}{{\itshape Contact}} \\
\rowcolor{tablehead}
\resulthead{Method} & \resulthead{gFID$\downarrow$} & \resulthead{gFVD$\downarrow$} & \resulthead{gFDD$\downarrow$} & \resulthead{ARR$\uparrow$} & \resulthead{Attr.$\uparrow$} & \resulthead{X-view$\downarrow$} & \resulthead{Car$\downarrow$} & \resulthead{Bounce$\downarrow$} \\
\midrule
\textcolor{gray}{Oracle} & \textcolor{gray}{8.47} & \textcolor{gray}{80.3} & \textcolor{gray}{0.274} & \textcolor{gray}{0.979} & \textcolor{gray}{0.950} & \textcolor{gray}{1.009} & \textcolor{gray}{0.536} & \textcolor{gray}{0.516} \\
\midrule
No state & 13.46 & 161.3 & 0.697 & 0.888 & 0.762 & 2.271 & 1.788 & 1.061 \\
\stripe Aux.\ head & 14.26 & 216.2 & 0.688 & 0.784 & 0.507 & 3.355 & 2.026 & 1.605 \\
Simulated & 13.37 & 182.8 & 0.637 & 0.811 & 0.609 & \best{1.217} & 1.751 & 1.454 \\
\stripe Regression & \second{12.73} & \second{154.4} & \second{0.600} & \second{0.916} & \second{0.810} & \best{1.217} & \best{1.580} & \best{0.860} \\
\oursrow \textbf{Ours} & \best{12.41} & \best{152.5} & \best{0.557} & \best{0.925} & \best{0.842} & \second{1.405} & \second{1.636} & \second{0.895} \\
\bottomrule
\end{tabular}
\end{table}

\noindent\textbf{Shared Dynamics Improve Multiplayer Generation.}
As shown in \cref{tab:main_comparison}, generating the shared state together with the views gives the best visual quality, cross-view consistency, and contact accuracy under matched budgets, together with the strongest control, reducing gFID from MIRA's 12.87 to 11.81 and cross-view error from 1.312 to 1.118. Solaris, $\gamma$-World, and WorldCast exchange information through attention, hub tokens, or a separately predicted state, yet all remain behind in quality and physical coherence as well as control. Exchanged features tell each view what the others render, whereas a generated state gives all views one ball to follow.

\noindent\textbf{Real-Time Generation Leads the Full Comparison.}
\Cref{tab:main_comparison} also shows that our one-step model, which runs in real time, surpasses every compared method, including 10-step MIRA, in quality, control, and cross-view consistency and gives the best 60-second scores, while four-step sampling surpasses four-step PSD on all ten metrics. Acceleration widens our lead: the two 10-step models are close in cross-view error, whereas at one step ours reaches 0.990 against 1.058 for MIRA, since shared-state distillation keeps every view on the generated state. MIRA keeps the lowest car-contact error, which its PSD student inherits by matching the teacher step by step.

\noindent\textbf{Transfer across Entity Representations.}
As shown in \cref{tab:cs2_comparison}, the same formulation transfers from ball--car dynamics to player states in Counter-Strike~2. Our teacher leads under the same budget, and under the full schedule our models lead every metric except gFVD, with four steps reaching the best gFID of 36.04 and one step the strongest control of all methods. Multics, fine-tuned from a pretrained video model with its own autoencoder, attains the lowest gFVD, while its gFDD is three times that of our students.

\begin{table*}[t]
\centering
\caption{\textbf{Ablation on distillation.} 4th-second scores on 256 Rocket League clips and final 10-second scores on 64 one-minute rollouts. All students distill the same teacher at 100k steps, and ranks compare one-step models.}
\label{tab:distillation_long}
\tablefont
\setlength{\tabcolsep}{2.5pt}
\renewcommand{\arraystretch}{1.18}
\begin{tabularx}{\linewidth}{l*{11}{Y}}
\toprule
\rowcolor{tablehead}
& & \multicolumn{4}{c}{{\itshape Quality and control}} & \multicolumn{2}{c}{{\itshape Multiplayer}} & \multicolumn{2}{c}{{\itshape Contact}} & \multicolumn{2}{c}{{\itshape 60 seconds}} \\
\rowcolor{tablehead}
\resulthead{Model} & \resulthead{Steps} & \resulthead{gFID$\downarrow$} & \resulthead{gFVD$\downarrow$} & \resulthead{gFDD$\downarrow$} & \resulthead{ARR$\uparrow$} & \resulthead{Attrib.$\uparrow$} & \resulthead{X-view$\downarrow$} & \resulthead{Car$\downarrow$} & \resulthead{Bounce$\downarrow$} & \resulthead{gFID$\downarrow$} & \resulthead{gFVD$\downarrow$} \\
\midrule
\textcolor{gray}{Teacher} & \textcolor{gray}{10} & \textcolor{gray}{12.28} & \textcolor{gray}{130.0} & \textcolor{gray}{0.571} & \textcolor{gray}{0.942} & \textcolor{gray}{0.879} & \textcolor{gray}{1.033} & \textcolor{gray}{1.403} & \textcolor{gray}{0.744} & \textcolor{gray}{17.97} & \textcolor{gray}{226.4} \\
\midrule
Teacher & 1 & 12.53 & 138.5 & 0.584 & \best{0.953} & \best{0.901} & 1.051 & \best{1.317} & \best{0.757} & 20.11 & 298.7 \\
\stripe PSD~\cite{hu2026mira}, same teacher & 1 & \second{12.29} & \best{123.8} & \second{0.535} & \second{0.951} & 0.889 & 1.133 & 1.471 & \second{0.864} & 17.58 & 219.1 \\
Stage 1 & 1 & 12.43 & \second{126.1} & \best{0.528} & 0.944 & 0.879 & 1.367 & 1.675 & 1.005 & \best{15.17} & \best{205.2} \\
\stripe Stage 2 with SGF~\cite{zhuang2026sgf} & 1 & 12.56 & 132.8 & 0.599 & 0.944 & 0.879 & \second{1.038} & 1.509 & 0.899 & 18.33 & 236.1 \\
\oursrow \textbf{Ours (Stage 2)} & 1 & \best{12.23} & 128.7 & \second{0.535} & 0.949 & \second{0.890} & \best{0.990} & \second{1.470} & 0.876 & \second{17.17} & \second{206.2} \\
\bottomrule
\end{tabularx}
\end{table*}

\begin{figure}[t]
  \centering
  \includegraphics[width=\linewidth]{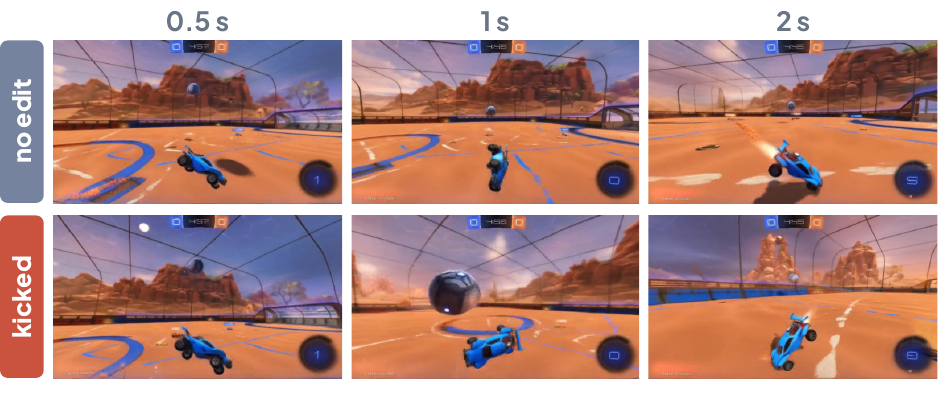}
  \caption{\textbf{Editing the ball state.} One view of our one-step model 0.5, 1, and 2 seconds after a 3000\,uu/s kick is written into the generated ball state, against the unedited rollout with the same actions.}
  \label{fig:intervention}
\end{figure}

\begin{figure*}[t]
  \centering
  \includegraphics[width=\linewidth]{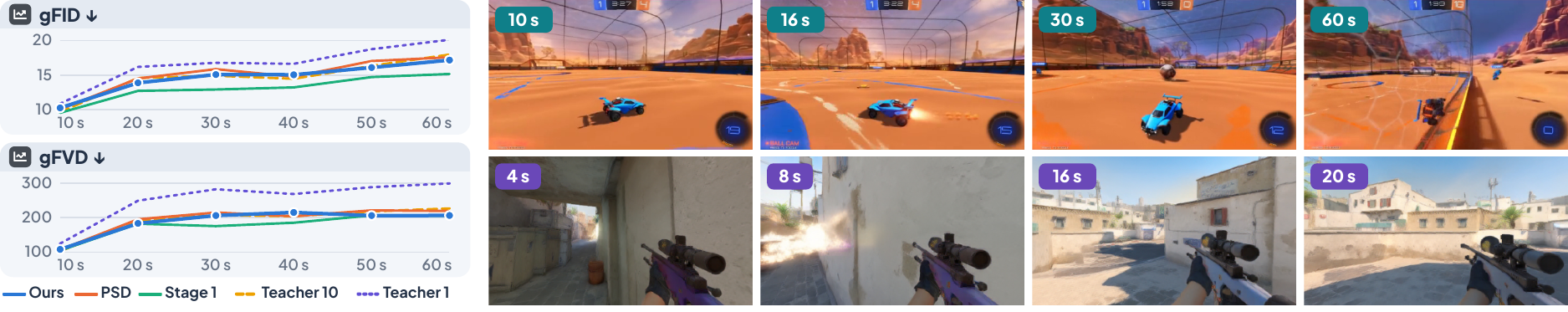}
  \caption{\textbf{Long rollouts.} \textit{Left:} Rocket League gFID and gFVD in 10-second windows over 64 one-minute clips. \textit{Right:} our one-step models on Rocket League and Counter-Strike~2.}
  \label{fig:long_rollout}
\end{figure*}

\noindent\textbf{Qualitative Assessment.}
\Cref{fig:qualitative} compares full-schedule models on both games. On Rocket League, MIRA turns a missed shot into a goal two seconds after the context, with the explosion, banner, and score of a goal, while our model follows the recording and keeps the score unchanged. On Counter-Strike~2, MIRA fades into a uniform fog, while our one-step model keeps the scene sharp.

\subsection{Ablation Study}
\label{sec:exp_ablation}

\noindent\textbf{State Supervision versus State Generation.}
As shown in \cref{tab:ablation_state}, generating the state gives the best quality and control among the ways of adding an explicit state to the same backbone. The auxiliary head represents WorldWeaver~\cite{mo2026worldweaver}, which predicts the state only as an auxiliary training loss, and simulated-state conditioning the simulate-then-render design of MASS~\cite{cai2026mass} and Khora~\cite{zhao2026khora}. The auxiliary head falls below even the model without state, since the state shapes training features but never constrains generation. The oracle row conditions the same model on the recorded future state, which is unavailable at inference, and shows what a perfect state offers. Replacing it with a simulated state keeps the views consistent but drops attribution from 0.950 to 0.609, below 0.842 for ours, since the generator follows simulator errors that no view can correct. Joint regression, which predicts the state with the same network in one deterministic pass, lowers cross-view and contact errors by predicting the mean state, but weakens appearance and control and provides no score for the distribution matching of shared-state distillation.

\noindent\textbf{Recovering Coherence after Acceleration.}
\Cref{tab:distillation_long} shows that both distillation stages are needed for a coherent one-step model. Stage~1 gives the best 60-second gFID, yet its cross-view error rises to 1.367, a disagreement that per-view quality metrics miss. Stage~2 trains on the student's own rollouts and lowers it to 0.990, the best among one-step models, while improving contact and keeping 60-second gFID below the teacher's. Direct one-step sampling and PSD stay closer to the teacher's short-horizon outputs and keep some short-horizon scores higher, but both drift more over a minute. Detached history suffices: letting future losses update the cached history through Self Gradient Forcing (SGF)~\cite{zhuang2026sgf} worsens all ten metrics and raises 60-second gFID from 17.17 to 18.33.

\subsection{World Editing and Long Rollouts}
\label{sec:exp_engine}

\noindent\textbf{The Generated State Controls Subsequent Views.}
Editing the generated state lets a designer or game engine inject events, such as a kick, directly into the world instead of searching for actions that cause them. In \cref{fig:intervention}, one change of the ball velocity sends the ball toward the camera within one second, while the unedited rollout keeps it far away. Over 64 clips, the strongest kick moves the ball in the commanded direction in 97\% of them, so the generated views follow the state they share.

\noindent\textbf{Sustained Generation with One-Step Dynamics.}
As shown in \cref{fig:long_rollout}, distillation keeps one-step generation stable over a minute. Direct one-step sampling of the teacher has the highest gFID in every 10-second window, while our student ends at 17.17, below the 10-step teacher's 17.97. A single step of the teacher returns the average of its possible outputs, a blurred frame that then enters the history, whereas the joint flow map learns to land on a sharp sample in one step. On both games, the one-step frames stay sharp until the end of the rollout.

\noindent\textbf{Real-Time Multiplayer Generation.}
Shared-state distillation brings simultaneous four-view generation above Rocket League's 20\,FPS rate. Our one-step model achieves 26.7\,FPS per view at $288\times512$, against 9.0\,FPS for the 10-step teacher, so all four views run faster than the game.

\section{Conclusion}
\label{sec:conclusion}

We presented \ours, a multiplayer world model with jointly generated entity states and video. Its shared state row ties physical dynamics to every view and enables coherent world editing. Under matched budgets, our model achieves state-of-the-art visual quality, cross-view consistency, and contact accuracy on Rocket League and transfers to Counter-Strike~2. Shared-state distillation brings it to \textbf{real time}, where the one-step model surpasses every compared method in visual quality, control, and cross-view consistency and gives the best one-minute rollouts, keeping the shared world coherent and editable for every player.

\appendix
\setcounter{figure}{0}
\setcounter{table}{0}
\renewcommand{\thefigure}{S\arabic{figure}}
\renewcommand{\thetable}{S\arabic{table}}
\renewcommand{\theHfigure}{S\arabic{figure}}
\renewcommand{\theHtable}{S\arabic{table}}
\renewcommand{\contentsname}{Appendix}
{\small\tableofcontents}
\addtocontents{toc}{\protect\setcounter{tocdepth}{2}}

\section{Method and Implementation Details}
\label{sec:supp_method}

This section provides the implementation specifications omitted from \cref{sec:method} for full reproducibility. \Cref{sec:supp_state} gives the exact entity schemas and quantitative design evidence, \cref{sec:supp_arch} specifies the backbone and token-grid dimensions, \cref{sec:supp_codecs} details both codecs, \cref{sec:supp_train_distill} lists training and distillation hyperparameters, and \cref{sec:supp_variants} documents the state ablations and reproduced baselines.

\subsection{State Representation and Design Choices}
\label{sec:supp_state}

\noindent\textbf{Entity Schemas.}
On Rocket League, each entity's 15-dimensional frame vector consists of 3D position (3), linear velocity (3), 6D rotation~\cite{zhou2019rotation} (6), and angular velocity (3), concatenated over two frames into $\st_t^e \in \mathbb{R}^{30}$. Because raw replay logs order cars differently per view, we canonically sort the four cars by player index so that car~$i$ always aligns with view~$i$ and action~$\act^i$. On Counter-Strike~2, each player's 19-dimensional vector holds 3D position (3), linear velocity (3), camera yaw as $(\sin\psi,\cos\psi)$ (2), pitch (1), health (1), armor (1), alive and airborne flags (2), and a six-way one-hot weapon class (6), ordered relative to the rendered player (self, teammates, then opponents).

\noindent\textbf{Quantitative Evidence for State Choices.}
Three measurements support the representation choices in \cref{sec:local}. First, under unit quaternions, consecutive frames flip sign (negative dot product) in 4.2\% of ball frames and 1.6\% of car frames, whereas 6D rotations jump in only 0.009\% of frames, all at kickoff resets and respawns. Second, raw physical state standard deviations range from 0.08 to 0.71, far below unit-variance video latents. Normalizing each attribute to unit variance per entity type brings the initial state loss (2.00) in line with the initial video loss (2.03), matching $\lambda=1$ in \cref{eq:joint}. Third, temporal compression factors of $1\times$, $2\times$, and $4\times$ merge 0\%, 21.5\%, and 34.9\% of Rocket League ball contacts into one latent step while median per-step displacement stays modest (49, 98, and 196\,uu), supporting $2\times$ video compression with per-frame states.

\subsection{Architecture and Token Grid}
\label{sec:supp_arch}

\noindent\textbf{Backbone and Token Layout.}
The 4.7B generator follows MIRA~\cite{hu2026mira}: 16 transformer blocks of width $d=4096$, 32 query heads, and 8 key--value heads using grouped-query attention~\cite{ainslie2023gqa} with adaptive layer normalization~\cite{peebles2023dit}. On Rocket League, each $288\times512$ view encodes to a $9\times16$ latent grid (patch size~1, 144 tokens per view). Stacking four views vertically with one 16-token register row and one 16-token state row forms a $38\times16=608$-token grid per latent step, where column~1 holds the ball, columns~2--5 hold the four cars in player order, and columns~6--16 hold learned padding. On Counter-Strike~2, two $18\times32$ views stack into $36\times32$ video tokens above the register and state rows. Across both games, the state layers add under one million parameters (0.02\% of the backbone).

\noindent\textbf{Action Conditioning.}
On Rocket League, each player's action embedding is summed with a learned player embedding, concatenated in canonical view order, and fused by one linear layer across the grid. On Counter-Strike~2, each view receives only its own player's action embedding together with the active weapon identity.

\subsection{Representation Autoencoders (Codecs)}
\label{sec:supp_codecs}

\begin{table*}[t]
\centering
\caption{\textbf{Extended comparison with multiplayer world models.} Extends \cref{tab:related_main} with each method's domain, player count, and inputs beyond video and actions (``labels'' are used only in training). RT denotes real-time generation, CS2 is Counter-Strike~2, CS:GO is Counter-Strike: Global Offensive, and crosses mark unsupported or unreported capabilities.}
\label{tab:related}
\setlength{\tabcolsep}{3.5pt}
\renewcommand{\arraystretch}{1.12}
\footnotesize
\begin{tabularx}{\linewidth}{l l c l l *{3}{>{\centering\arraybackslash}p{0.72cm}} X}
\toprule
\rowcolor{tablehead}
\textbf{Method} & \textbf{Data} & \textbf{Players} & \textbf{World State} & \textbf{State From} & \textbf{Read} & \textbf{Edit} & \textbf{RT} & \textbf{Extra} \\
\midrule
MIRA~\cite{hu2026mira} & Rocket League & 4 & \tNone & -- & \bno & \bno & \byes & None \\
\rowcolor{tablestripe}
Solaris~\cite{savva2026solaris} & Minecraft & 2 & \tNone & -- & \bno & \bno & \bno & None \\
WorldWeaver~\cite{mo2026worldweaver} & Minecraft & 2 & \tImplicit & Registers & \byes & \bno & \bno & State labels \\
\rowcolor{tablestripe}
$\gamma$-World~\cite{liu2026gamma} & Minecraft & 2--4 & \tImplicit & Hub tokens & \bno & \bno & \byes & None \\
MultiWorld~\cite{wu2026multiworld} & It Takes Two, robots & 2--4 & \tImplicit & Global encoder & \bno & \bno & \bno & None \\
\rowcolor{tablestripe}
Prisma-World~\cite{sun2026prisma} & UE5 scenes & 2--4 & \tNone & -- & \bno & \bno & \bno & Cameras, minimap \\
Multics~\cite{huang2026multics} & CS2 & 4--10 & \tImplicit & Group, global tokens & \bno & \bno & \bno & Cameras \\
\rowcolor{tablestripe}
Khora~\cite{zhao2026khora} & CS:GO & 2--8 & \tExplicit & Separate dynamics & \byes & \bno & \byes & Scene prior, state labels \\
WorldCast~\cite{ye2026worldcast} & CS2 & 2--16 & \tExplicit & Separate estimator & \byes & \bno & \byes & Map assets, state labels \\
\rowcolor{tablestripe}
MultiGen~\cite{po2026multigen} & Doom & 2--3 & \tExplicit & External memory & \byes & \byes & \byes & Level map, pose labels \\
\midrule
\rowcolor{oursrow}
\textbf{Ours} & Rocket League, CS2 & 4, 2 & \tExplicit & \textbf{Joint generation} & \byes & \byes & \byes & State labels \\
\bottomrule
\end{tabularx}
\end{table*}

\noindent\textbf{Rocket League Codec.}
Following MIRA, we retrain the representation autoencoder from scratch with a frozen DINOv3-L encoder~\cite{simeoni2025dinov3} at $288\times512$ and 20\,FPS, using $2\times$ temporal compression and 32 latent channels. On the full test set of 2{,}043 clips, it surpasses MIRA's reported reconstruction on every metric (30.21 vs.\ 29.7\,dB PSNR, 0.899 vs.\ 0.891 SSIM, and 0.050 vs.\ 0.051 LPIPS), whereas $4\times$ temporal compression drops PSNR by 1.49\,dB to 28.72\,dB and worsens LPIPS to 0.085.

\noindent\textbf{Counter-Strike~2 Codec.}
During fast mouse flicks, the camera turns by 27$^\circ$ between consecutive frames at Rocket League's 20\,FPS rate in the 99th percentile, so we keep every frame ($1\times$ temporal factor) with $32\times$ spatial compression at $576\times1024$ and 64 latent channels, trained from scratch for 30k steps. At 15k steps, it reaches 26.12\,dB PSNR and 0.221 LPIPS, vs.\ 19.00\,dB and 0.386 LPIPS for the Rocket League codec.

\subsection{Training, Inference, and Shared-State Distillation}
\label{sec:supp_train_distill}

\noindent\textbf{Joint Training and Inference.}
Training clips cover 80 video frames (40 latent steps) on Rocket League and 64 latent steps in Counter-Strike~2 multiplayer training, with gradient clipping at norm 1.0, EMA decay 0.999, 10\% action dropout, and a learned start token. Single-player pretraining uses global batch size 64 for 30k steps, followed by 30k or 100k multiplayer steps on Rocket League and 10k or 20k on Counter-Strike~2. The state-ablation models in \cref{tab:ablation_state} train for 10k multiplayer steps from their respective single-player checkpoints. At inference on Rocket League, rollouts start from 38 context frames and re-noise each generated step to $\tau=0.2$ before caching, applying state edits first.

\noindent\textbf{Stage~1: Joint Flow-Map Distillation.}
Stage~1 adapts AnyFlow~\cite{gu2026anyflow} with diffusion, consistency, and jump weights 0.5, 0.35, and 0.15 for 6{,}000 steps at learning rate $5\times10^{-5}$ on ground-truth histories.

\noindent\textbf{Stage~2: On-Policy Refinement.}
Stage~2 unrolls the Stage~1 Rocket League student over 38 latent steps (76 frames) on its own re-noised history and optimizes for 1{,}500 steps at learning rate $2\times10^{-6}$, updating gradients only on the current step under the four terms of \cref{eq:stage2}:
\begin{itemize}
  \item \textbf{Distribution matching} (weight 0.5): the frozen 10-step teacher and an online fake-score model updated at every step score 12-latent windows across $\{1, 2, 4, 8, 16\}$ steps.
  \item \textbf{Flow-map anchor} (weight 2.0): keeps $\mathcal{L}_{\mathrm{map}}$ from Stage~1 to preserve sharp one-step appearance.
  \item \textbf{State alignment} (weight 1.0): matches $\hat{\st}_t$ to a four-step teacher sample $\tilde{\st}_t$ from the same noise and cached history.
  \item \textbf{View alignment} (weight 0.1, enabled after step 200): a frozen state probe trained on recorded Rocket League latents reads the ball and ego car (excluding the other three visually ambiguous cars) from each view's latents and aligns them to $\operatorname{sg}(\hat{\st}_t)$ by entity-normalized MSE. It is omitted on Counter-Strike~2, which has no state probe.
\end{itemize}

\subsection{State Ablation Variants and Reproduced Baselines}
\label{sec:supp_variants}

\noindent\textbf{State Variants and Standalone Simulator.}
All variants in \cref{tab:ablation_state,tab:supp_ablation_single} share the 4.7B backbone and schedule, matching WorldWeaver~\cite{mo2026worldweaver} (\textit{Auxiliary head}) and the simulate-then-render design of MASS~\cite{cai2026mass} and Khora~\cite{zhao2026khora} (\textit{Simulated state}). For \textit{Simulated state} and WorldCast$^\dagger$, we train a 4-layer causal transformer (width 256) on 38k Rocket League clips to predict residual next-step states. On 3{,}420 test clips, it achieves ball position errors of 221, 535, and 1{,}381\,uu at 0.5, 1.0, and 2.1\,s, against 229, 750, and 2{,}327\,uu for constant-velocity extrapolation, 41\% lower at the longest horizon.

\noindent\textbf{Reproduced Communication Schemes.}
On our 4.7B backbone, \textit{Solaris$^\dagger$}~\cite{savva2026solaris} uses full cross-player spatial attention with per-view actions, \textit{$\gamma$-World$^\dagger$}~\cite{liu2026gamma} exchanges information solely through eight shared hub tokens, and \textit{WorldCast$^\dagger$}~\cite{ye2026worldcast} isolates player views and coordinates them only through one explicit state row driven in closed loop by the simulator above.

\section{Experimental Details}
\label{sec:supp_details}

\Cref{sec:supp_data} documents the datasets and evaluation splits, \cref{sec:supp_baselines} lists baseline training schedules, \cref{sec:supp_metrics} gives the metric definitions, and \cref{sec:supp_runtime} gives runtime timings.

\subsection{Datasets and Evaluation Splits}
\label{sec:supp_data}

\begin{table}[t]
\centering
\caption{\textbf{Dataset and evaluation protocol summary.} All test matches are disjoint from training. On Counter-Strike~2, 16 of the 19 disjoint test matches remain after excluding three matches that overlap with OpenCS2~\cite{blanchon2026opencs2}.}
\label{tab:supp_data}
\tablefont
\setlength{\tabcolsep}{4pt}
\renewcommand{\arraystretch}{1.18}
\begin{tabularx}{\linewidth}{l Y Y}
\toprule
\rowcolor{tablehead}
\resulthead{Property} & \resulthead{Rocket League} & \resulthead{Counter-Strike~2} \\
\midrule
Source & MIRA release~\cite{hu2026mira} & Dust~II recordings \\
\stripe Frame rate & 20\,FPS & 30\,FPS \\
Codec resolution & $288\times512$ & $576\times1024$ \\
\stripe Temporal compression & $2\times$ & $1\times$ \\
Training matches & 15{,}769 & 742 (15{,}251 rounds) \\
\stripe Disjoint test matches & 62 & 16 (of 19) \\
State per entity & 15 values / frame & 19 values / frame \\
\stripe Short evaluation clips & 256 (4\,s) & 256 (4\,s) \\
Context / generated frames & 38 / 80 & 60 / 120 \\
\stripe Long rollout clips & 64 (60\,s) & -- \\
Edit evaluation clips & 64 & -- \\
\bottomrule
\end{tabularx}
\end{table}

\Cref{tab:supp_data} summarizes both datasets and clip splits, with all test matches strictly disjoint from training.

\noindent\textbf{Datasets.}
Rocket League uses the public four-player release of MIRA (about 1{,}992 match hours) with synchronized video, actions, and ball--car physics logs. Counter-Strike~2 uses our own Dust~II recordings rendered at 1080p and 64 ticks per second with hands and weapons visible, no HUD overlay, and per-frame player states, while models train and evaluate at 30\,FPS. To cover deaths, Counter-Strike~2 clips include up to six seconds before death and two seconds of black screen with zeroed actions and state.

\noindent\textbf{Fixed Clip Lists.}
Every model is evaluated from identical context frames with the same scoring code on fixed test lists: 256 short Rocket League clips (at most 5 per match), 256 short Counter-Strike~2 clips from the 16 test matches not overlapping OpenCS2~\cite{blanchon2026opencs2}, 64 one-minute Rocket League clips, and the first 64 short Rocket League clips for edits.

\subsection{Compared Methods and Schedules}
\label{sec:supp_baselines}

\Cref{tab:related} extends \cref{tab:related_main} with each method's domain, player count, and inputs beyond video and actions.

\noindent\textbf{External Baselines.}
MIRA is retrained from its official code with the same budgets as \ours, and its 1-step and 4-step PSD students report their best checkpoints. MultiWorld~\cite{wu2026multiworld} trains for 40k steps at batch size 64 with cosine decay from $5\times10^{-5}$ to $10^{-5}$. Multics~\cite{huang2026multics} trains at learning rate $3\times10^{-5}$ for 35k steps at batch size 16 on Rocket League (expanding its temporal window from 7 to 21 latents at 10k steps) and 18k steps at double batch size on Counter-Strike~2 (expanding at 5k steps), with its optional camera input disabled so all methods share the same inputs.

\noindent\textbf{Same-Backbone Models.}
Solaris$^\dagger$, $\gamma$-World$^\dagger$, WorldCast$^\dagger$, and \ours start from the same 30k-step single-player model and follow the matched-budget schedules in \cref{sec:supp_train_distill}, with each distilled student keeping its teacher's action conditioning.

\subsection{Evaluation Metrics}
\label{sec:supp_metrics}

\begin{table}[t]
\centering
\caption{\textbf{Runtime breakdown of the final Rocket League models.} Four views generated together at $288\times512$ (two frames per latent step), averaged over three runs of 300 steps. Serial mode runs denoising and decoding sequentially, while pipelined compiled mode overlaps them.}
\label{tab:supp_runtime}
\tablefont
\setlength{\tabcolsep}{2pt}
\renewcommand{\arraystretch}{1.18}
\begin{tabularx}{\linewidth}{l*{4}{Y}}
\toprule
\rowcolor{tablehead}
\resulthead{Configuration} & \resulthead{Denoise\\(ms)$\downarrow$} & \resulthead{Decode\\(ms)$\downarrow$} & \resulthead{Total\\(ms/lat.)$\downarrow$} & \resulthead{FPS /\\view$\uparrow$} \\
\midrule
\blockrow{5}{Serial (BF16, uncompiled)} \\
Teacher (10 steps) & 257.9 & 131.1 & 389.0 & 5.1 \\
\stripe One-step variants & \best{55.6--55.8} & 130.7--131.3 & \best{186.4--187.0} & \best{10.7} \\
\midrule
\blockrow{5}{Pipelined decoding (compiled)} \\
Teacher (10 steps) & -- & -- & 212--223 & 9.0--9.4 \\
\oursrow \textbf{Ours (1 step)} & -- & -- & \best{74--75} & \best{26.6--27.0} \\
\bottomrule
\end{tabularx}
\end{table}

\begin{table*}[t]
\centering
\caption{\textbf{Single-player ablation on how the state enters the model.} Single-player Rocket League after 30k steps, mirroring \cref{tab:ablation_state}. Quality and control are scored at the fourth second on 2{,}048 clips, and contact errors on 600 clips relative to straight-line extrapolation. \textit{Edit} marks whether generated frames follow state edits.}
\label{tab:supp_ablation_single}
\tablefont
\setlength{\tabcolsep}{2.2pt}
\renewcommand{\arraystretch}{1.18}
\begin{tabularx}{\linewidth}{l*{9}{Y}}
\toprule
\rowcolor{tablehead}
& \multicolumn{4}{c}{{\itshape Quality and control (4th second)}} & \multicolumn{4}{c}{{\itshape Ball after contacts}} & \\
\rowcolor{tablehead}
\resulthead{Method} & \resulthead{gFID$\downarrow$} & \resulthead{gFVD$\downarrow$} & \resulthead{gFDD$\downarrow$} & \resulthead{ARR$\uparrow$} & \resulthead{Recall$\uparrow$} & \resulthead{Deflection$\downarrow$} & \resulthead{Car$\downarrow$} & \resulthead{Bounce$\downarrow$} & \resulthead{Edit} \\
\midrule
\textcolor{gray}{Oracle (recorded future state)} & \textcolor{gray}{7.10} & \textcolor{gray}{71.0} & \textcolor{gray}{0.265} & \textcolor{gray}{0.993} & \textcolor{gray}{--} & \textcolor{gray}{--} & \textcolor{gray}{--} & \textcolor{gray}{--} & \textcolor{gray}{\xmark} \\
\midrule
No state (MIRA) & 11.29 & 171.5 & 0.766 & \best{0.938} & 0.834 & 74.2$^\circ$ & 1.795 & 1.450 & \bno \\
\stripe Auxiliary head & 15.47 & 232.4 & 0.728 & -- & -- & -- & -- & -- & \bno \\
Simulated state & 11.90 & 193.6 & 0.683 & 0.863 & -- & -- & -- & -- & \bno \\
\stripe Joint regression & \second{10.27} & \second{145.4} & \best{0.514} & \second{0.932} & \second{0.895} & \second{48.4$^\circ$} & \second{1.270} & \best{1.007} & \byes \\
\oursrow \textbf{Joint generation (Ours)} & \best{10.10} & \best{136.3} & \second{0.518} & \best{0.938} & \best{0.903} & \best{46.6$^\circ$} & \best{1.209} & \second{1.040} & \byes \\
\bottomrule
\end{tabularx}
\end{table*}

\noindent\textbf{Visual Quality (gFID, gFVD, gFDD).}
We compute gFID with Inception-V3~\cite{szegedy2016inception}, gFVD with StyleGAN-V's I3D network~\cite{carreira2017i3d,skorokhodov2022styleganv}, and gFDD with DINOv3-B features, scoring the fourth one-second window of short clips and the last ten-second window of one-minute rollouts.

\noindent\textbf{Action Recoverability Ratio (ARR).}
A frozen action probe (DINOv3-B with attention pooling trained on real video) predicts pressed keys per window. With $\mathrm{AP}_k^{\mathrm{gen}}$ and $\mathrm{AP}_k^{\mathrm{rec}}$ denoting average precision for key $k$ on generated and reconstructed video,
\begin{equation}
\mathrm{ARR}=\frac{1}{|K|}\sum_{k\in K}\frac{\mathrm{AP}_k^{\mathrm{gen}}}{\mathrm{AP}_k^{\mathrm{rec}}},
\label{eq:supp_arr}
\end{equation}
averaged over views. The set $K$ includes keys pressed in at least 1\% of windows, keeping all nine Rocket League keys and dropping four rare Counter-Strike~2 keys pressed in fewer than 50 of about 9{,}700 windows.

\noindent\textbf{Action Attribution (Attr.).}
Running the action probe across all view--player pairs forms a $P\times P$ matrix $A$, where $A_{ii}$ scores player $i$'s action in view~$i$ and $A_{ij}$ ($i\neq j$) measures cross-view leakage. Defining the diagonal contrast $c$ and normalizing against reconstructed video gives
\begin{equation}
c=\frac{\operatorname{mean}_i A_{ii}}{\operatorname{mean}_{i\neq j} A_{ij}},\qquad \mathrm{Attr.}=\frac{c^{\mathrm{gen}}-1}{c^{\mathrm{rec}}-1},
\label{eq:supp_attr}
\end{equation}
computed on the same windows as ARR, where 1 matches the player-to-view specificity of real footage.

\noindent\textbf{Cross-View Error (X-view).}
A frozen state probe trained on recorded latents reads the 3D ball position independently from each Rocket League view. Averaging the per-frame spatial spread across the four views gives $\sigma$, and the reported ratio $\sigma^{\mathrm{gen}}/\sigma^{\mathrm{rec}}$ normalizes out occlusion uncertainty so that reconstructed video scores 1.0.

\noindent\textbf{Physical Contact Metrics.}
Contacts are detected from discontinuities in recorded ball velocity and split into \textit{car contacts} (car nearby, ball away from arena walls) and \textit{surface bounces} (all others). \textit{Contact error} is the median distance between the probed and recorded ball 20 frames (1\,s) after impact, divided by straight-line extrapolation error (reconstructed video scores 0.51 on car contacts and 0.49 on bounces). In \cref{tab:supp_ablation_single}, we also report \textit{contact recall} (fraction of recorded contacts showing a velocity change in the probed trajectory) and \textit{deflection error} (median angular error between probed and recorded post-contact directions).

\noindent\textbf{Edit Following.}
We add a velocity kick toward the arena centerline to the generated ball state before caching and track the visual response with the state probe. Unlike pixel-space video editing~\cite{wu2025veditbench,gao2026paistudio,tang2026paiactor}, a state edit steers the shared world from which all later views are generated. We report median ball displacement along the kick, directional compliance (\textit{Dir.}), and four-view disagreement relative to the unedited rollout (\textit{Disagr.}).

\subsection{Runtime Benchmarking}
\label{sec:supp_runtime}

We time simultaneous four-view Rocket League generation at $288\times512$ over three runs of 300 latent steps after 20 warmup steps. As shown in \cref{tab:supp_runtime}, one-step denoising cuts generator latency by $4.6\times$ in serial execution (257.9 to 55.6--55.8\,ms), leaving streaming decoding as the dominant cost. Overlapping compiled decoding with generation lifts our one-step student to 26.6--27.0\,FPS per view (26.7\,FPS in the main text), well above Rocket League's 20\,FPS rate.

\section{Additional Results and Analysis}
\label{sec:supp_results}

This section provides targeted evidence supporting our three main claims. \Cref{sec:supp_single_player} examines whether joint state generation already strengthens physical dynamics in a single view, \cref{sec:supp_edit_strength} tests whether shared-state edits yield proportional, multi-view consistent motion across impulse strengths, and \cref{sec:supp_cs2_transfer} evaluates action conditioning, scaling, and long-horizon stability on Counter-Strike~2.

\subsection{Single-Player State Ablation and Training Dynamics}
\label{sec:supp_single_player}

\begin{table}[t]
\centering
\caption{\textbf{Controlled ball editing across impulse strengths.} Median ball displacement (in uu) in generated frames after velocity kicks of 750, 1{,}500, and 3{,}000\,uu/s on 64 Rocket League clips. For the strongest kick, \textit{Dir.} gives directional compliance and \textit{Disagr.} the four-view disagreement normalized by the unedited rollout.}
\label{tab:kick}
\tablefont
\setlength{\tabcolsep}{1.2pt}
\renewcommand{\arraystretch}{1.18}
\begin{tabularx}{\linewidth}{l*{6}{Y}}
\toprule
\rowcolor{tablehead}
\resulthead{Model} & \resulthead{Steps} & \resulthead{750} & \resulthead{1{,}500} & \resulthead{3{,}000} & \resulthead{Dir.$\uparrow$} & \resulthead{Disagr.$\downarrow$} \\
\midrule
Teacher & 10 & \best{805} & \best{1{,}880} & \best{3{,}151} & \best{0.97} & \second{1.34} \\
\stripe PSD~\cite{hu2026mira} & 1 & \second{771} & 1{,}674 & 2{,}957 & \second{0.95} & 1.45 \\
Stage~1 & 1 & 703 & \second{1{,}818} & \second{3{,}109} & \second{0.95} & 1.38 \\
\oursrow \textbf{Ours (Stage~2)} & 1 & 669 & 1{,}736 & 2{,}956 & \best{0.97} & \best{1.25} \\
\bottomrule
\end{tabularx}
\end{table}

\begin{figure*}[t]
  \centering
  \includegraphics[width=\linewidth]{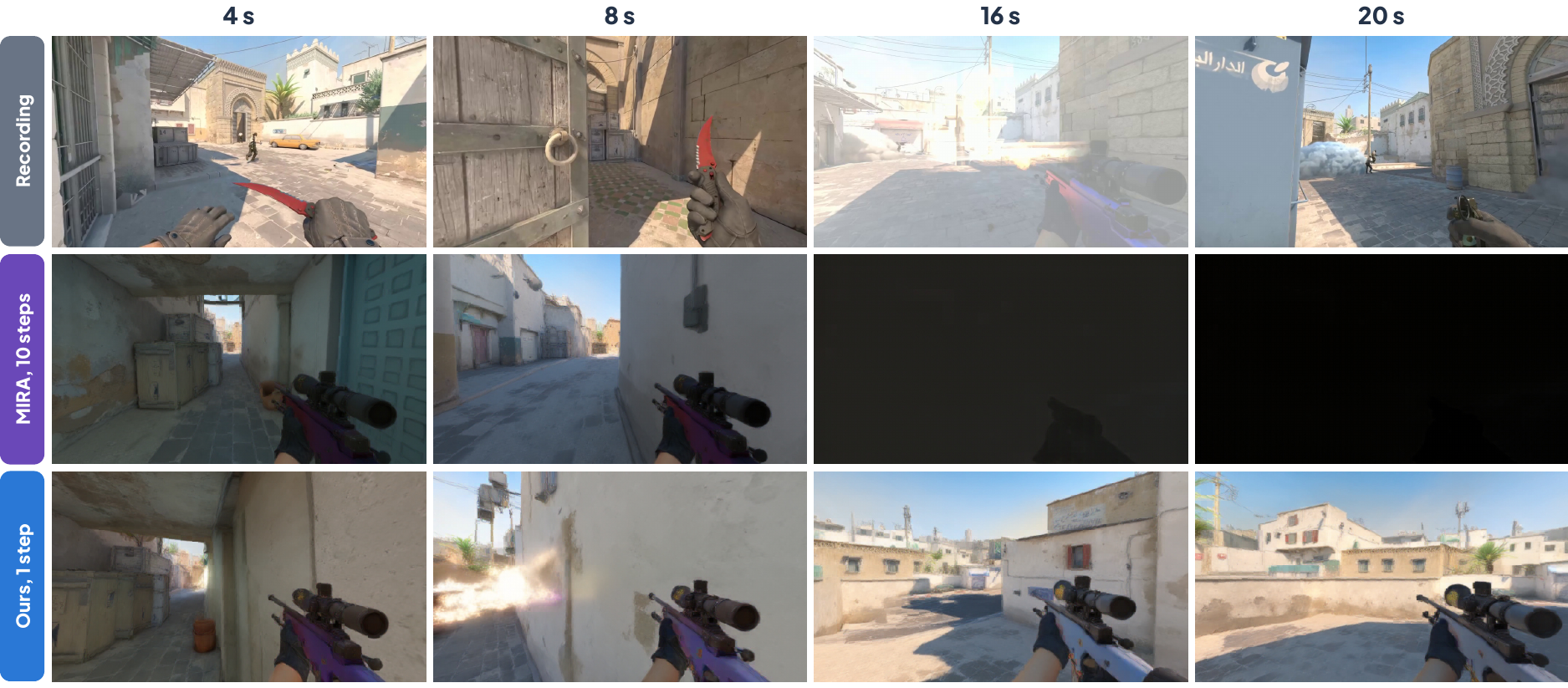}
  \caption{\textbf{Twenty-second Counter-Strike~2 continuation.} The recording, MIRA's 20k-step teacher with 10 sampling steps, and our final local-action student with one step, from the same two-second context and actions. Our student keeps Dust~II geometry, lighting, and the sniper rifle sharp through 20 seconds, while MIRA darkens and collapses to black by 16--20 seconds.}
  \label{fig:supp_cs2_long}
\end{figure*}

\Cref{tab:ablation_state} of the main paper shows that joint state generation outperforms alternative state designs on four-player Rocket League. To test whether this gain already holds in a single view before multiplayer fusion, we compare the same variants after 30k single-player steps.

\noindent\textbf{Single-Player State Ablation.}
Even with one player view, \ours gives the best gFID, gFVD, contact recall, deflection, and car-contact error in \cref{tab:supp_ablation_single} and matches MIRA's ARR, lowering gFVD from 171.5 to 136.3 and cutting post-contact deflection error by $27.6^\circ$. By contrast, both \textit{Auxiliary head} and \textit{Simulated state} fall behind the video-only baseline in gFID and gFVD, confirming that decoupling state supervision or dynamics from generation harms visual synthesis even before multiplayer fusion. \textit{Joint regression} improves contact accuracy over the no-state baseline by predicting the conditional mean state, yet trails our generative model in gFID, gFVD, ARR, and car contacts while providing no score for shared-state distillation. Joint dynamics prediction therefore improves core physical modeling from the single-player stage onward.

\noindent\textbf{Training Dynamics.}
Across eight single-player checkpoints under the same protocol, this gain emerges early and widens with training. \ours overtakes the video-only MIRA baseline after 8k steps, opens a 21.7\% lead in gFDD by 20k steps, and leads on all Fr\'echet distances and contact metrics by 30k steps while matching ARR.

\subsection{World Editing Across Impulse Strengths}
\label{sec:supp_edit_strength}

In \cref{sec:exp_engine} and \cref{fig:intervention}, editing the ball's velocity redirects the ball across all four views. Here we test whether generated views scale with edit strength and keep cross-view agreement after distillation.

\Cref{tab:kick} shows that generated ball displacement scales monotonically across all three impulse magnitudes for every model, growing from 669 to 2{,}956\,uu for our final one-step student, so the generator follows the physical strength of an edit instead of a binary switch. At the strongest kick, our Stage~2 student matches the 10-step teacher's 97\% directional compliance while reaching the lowest four-view disagreement of all models (1.25 against 1.45 for PSD). On-policy refinement with view alignment therefore keeps edited worlds more geometrically consistent across players than standard progressive distillation.

\subsection{Counter-Strike~2 Action Conditioning and Scaling}
\label{sec:supp_cs2_transfer}

Counter-Strike~2 uses first-person views across a large map where players rarely see one another, 19-dimensional player states, and $1\times$ temporal resolution. We examine action conditioning, longer training, and 20-second stability.

\begin{table}[t]
\centering
\caption{\textbf{Action conditioning on Counter-Strike~2.} Our 10-step model with each player's action concatenated into one vector or given only to its own view, at both budgets of \cref{tab:cs2_comparison}.}
\label{tab:supp_action_fusion}
\tablefont
\setlength{\tabcolsep}{2.5pt}
\renewcommand{\arraystretch}{1.18}
\begin{tabularx}{\linewidth}{l*{5}{Y}}
\toprule
\rowcolor{tablehead}
\resulthead{Actions} & \resulthead{gFID$\downarrow$} & \resulthead{gFVD$\downarrow$} & \resulthead{gFDD$\downarrow$} & \resulthead{ARR$\uparrow$} & \resulthead{Attr.$\uparrow$} \\
\midrule
\blockrow{6}{Same budget, 10k steps} \\
Concat & 44.11 & 738.9 & 2.196 & 0.683 & 0.410 \\
\oursrow \textbf{Local} & \best{42.23} & \best{601.4} & \best{2.180} & \best{0.688} & \best{0.420} \\
\midrule
\blockrow{6}{Full schedule, 20k steps} \\
Concat & 41.95 & 565.6 & 2.289 & 0.681 & 0.408 \\
\oursrow \textbf{Local} & \best{40.84} & \best{563.4} & \best{2.168} & \best{0.709} & \best{0.438} \\
\bottomrule
\end{tabularx}
\end{table}

\noindent\textbf{Local vs.\ Concatenated Action Conditioning.}
\Cref{tab:supp_action_fusion} validates our design choice in \cref{sec:base}: giving each view only its own player's action (\textit{Local}) outperforms concatenated actions on all five visual and control metrics under both training budgets. For example, local conditioning lowers matched-budget gFVD from 738.9 to 601.4 and raises full-schedule ARR from 0.681 to 0.709, consistent with players who rarely see each other.

\noindent\textbf{Matched Quality and Longer Training.}
Adding explicit player states keeps gFID on Counter-Strike~2: the single-player model matches the video-only one in fourth-second gFID (62.77 against 63.12). Longer multiplayer training also pays off: an earlier model that averages the players' actions lowers fourth-second gFID from 45.95 at 5k steps to 38.61 at 90k and nearly halves gFVD from 790 to 404, so the 20k-step budget of \cref{tab:cs2_comparison} leaves room for further gains.

\noindent\textbf{Long-Horizon Visual Stability.}
Finally, \cref{fig:supp_cs2_long} compares MIRA's 10-step teacher with our one-step student over 20 seconds on Dust~II from the same context and actions. Whereas MIRA darkens at 16~s and collapses to black by 20~s, our student keeps sharp geometry, steady daylight, and the sniper rifle throughout at $10\times$ fewer steps.

\section{Broader Impact and Public Resources}
\label{sec:supp_impact}

\noindent\textbf{Broader Impact.}
Explicit, editable multiplayer world models let game designers prototype mechanics, test level interactions, and inject scripted events directly in neural simulation, while giving embodied AI researchers a fast multi-agent environment. Because realistic generated gameplay could be mistaken for genuine footage of real players, synthesized clips should be clearly watermarked or labeled as generated when shared publicly.

\noindent\textbf{Public Resources.}
\Cref{tab:supp_resources} lists the public datasets, codebases, and models we use and the role of each.

\begin{table}[t]
\centering
\caption{\textbf{Public resources used in this work.}}
\label{tab:supp_resources}
\tablefont
\setlength{\tabcolsep}{4pt}
\renewcommand{\arraystretch}{1.18}
\begin{tabularx}{\linewidth}{l X}
\toprule
\rowcolor{tablehead}
\resulthead{Resource} & \resulthead{Use} \\
\midrule
MIRA data and code~\cite{hu2026mira} & Rocket League data, baseline, PSD \\
\stripe MultiWorld code~\cite{wu2026multiworld} & Baseline \\
Multics code~\cite{huang2026multics} & Baseline \\
\stripe AnyFlow code~\cite{gu2026anyflow} & Stage~1 objective \\
DINOv3~\cite{simeoni2025dinov3} & Codec encoder, gFDD, probes \\
\stripe Inception-V3~\cite{szegedy2016inception} & gFID \\
I3D~\cite{carreira2017i3d,skorokhodov2022styleganv} & gFVD \\
\stripe OpenCS2~\cite{blanchon2026opencs2} & Excluded from test matches \\
\bottomrule
\end{tabularx}
\end{table}

\clearpage
{
    \small
    \bibliographystyle{ieeenat_fullname}
    \bibliography{main}
}

\end{document}